\documentclass[11pt]{article}
\usepackage[preprint]{acl}

\usepackage{latexsym}
\usepackage{amsmath}
\usepackage{booktabs}
\usepackage{multirow}
\usepackage{graphicx}
\usepackage{microtype}

\usepackage{iftex}
\ifPDFTeX
  \errmessage{^^J^^J*** This paper requires XeLaTeX (xeCJK for Chinese text). ***^^J*** Overleaf: Menu (top-left) -> Compiler -> XeLaTeX, then Recompile.^^J}
\fi

\usepackage{xeCJK}
\newcommand{\taskname}{TripitakaBench}

\title{Who Translated the Buddha's Word?\\
\taskname{}: Attributing, Dating, and\\
Classifying a Millennium of Chinese Sutras}

\author{Tianlin Zhang \\
  Independent Researcher \\
  \texttt{zhangtianlin668@163.com}
  \And
  Pei Quan \\
  Beijing University of Technology  \\
  \texttt{quanpei@bjut.edu.cn}}

\begin{document}
\maketitle
\raggedbottom

\begin{abstract}
Chinese Buddhist scriptures preserve centuries of cross-cultural translation, but digitization \citep{zhang2026chinese} alone does not provide a controlled basis for natural language processing (NLP) evaluation.
We introduce \taskname{}, a unified benchmark of 5,413 paragraphs from 1,010 sutras of the Taisho canon for translator attribution, period classification, and canonical-division classification.
Labels are derived from historical colophons and catalogue records. We filter label-bearing passage, group overlapping text families, and keep training and test sutras separate.
On the full test splits, character $n$-gram Naive Bayes scores 0.275/0.207/0.306, whereas Ancient-Chinese BERT scores 0.273/0.303/0.407 across the three tasks.
On a common 200-item evaluation sample per task, the accuracy of zero-shot large language models (LLMs) ranges from 0.355 to 0.620 for translator attribution, 0.280 to 0.550 for period classification, and 0.410 to 0.695 for canonical-division classification. Evaluation results reveal task-dependent model behavior and persistent challenges across the three tasks; we further audit shared passages and potential memorization.
\taskname{} provides a unified foundation for evaluating language models on Chinese Buddhist texts and for catalogue-based computational research into their translation history. The benchmark will be publicly released.
\end{abstract}

\section{Introduction}
\label{sec:intro}

Chinese Buddhist scriptures preserve a millennium of translation across India, Central Asia, and China and form a major part of East Asian textual heritage \footnote{\url{https://www.cbeta.org}; Texts distributed under CC BY-NC-SA 4.0. Accessed September 2026}.
Translator credits, translation dates, and canonical divisions organize evidence for studying the transmission and interpretation of these texts. Bringing these distinctions into NLP evaluation connects model assessment with questions central to Buddhist textual scholarship.

Previous work examines translator attribution \citep{lu2025attribution} and catalog classification \citep{huang2024catalogs}. MITRA supports multilingual translation and retrieval \citep{nehrdich2026mitra}, while DharmaBench evaluates Sanskrit and Tibetan rather than Chinese \citep{hashiloni2025dharmabench}.
These lines of work do not yet provide a common evaluation setting in which translation attribution, historical period, and canonical organization can be studied together for the Chinese Buddhist corpus.

\taskname{} provides this setting with 5,413 paragraphs from 1,010 sutras and labels normalized against 931 catalogue records. The tasks measure agreement with catalogue metadata rather than independently verified authorship or composition dates. Label filtering, text-family grouping, and splits that account for sutra identity help mitigate shortcuts from metadata cues and overlapping passages. Since these controls cannot rule out pretraining exposure, we also analyze verbatim continuation and compare accuracy on famous and obscure texts.

Recognizing Buddhist content alone does not demonstrate the ability to distinguish translation periods or translators. The three tasks capture complementary aspects of the corpus. Canonical division describes a text’s category within the canon, period its attributed translation era, and translator attribution its recorded translator. Evaluating these tasks within a common framework enables assessment of model performance across these distinct dimensions. The labels reflect catalogue judgments across editions and textual traditions rather than definitive historical conclusions. Our filtering, text-family grouping, and contamination audits support NLP research on this culturally important, underrepresented corpus, while philological judgment remains essential to interpreting model predictions.

\noindent Our contributions are as follows.
\begin{itemize}
\setlength{\topsep}{2pt}
\setlength{\partopsep}{0pt}
\setlength{\itemsep}{0pt}
\setlength{\parsep}{0pt}
\item We introduce, to our knowledge, the first unified benchmark for Chinese Buddhist texts that combines translator attribution, translation-period classification, and canonical-division classification, thereby treating translation history as a multi-dimensional evaluation problem rather than a single attribution task.
\item We develop a construction and audit protocol for a canon with shared passages, variant editions, and historically layered metadata, combining text-family grouping, leakage filtering, and a targeted contamination audit.
\item We establish supervised and zero-shot baselines and show that model performance is task-dependent, highlighting the need to evaluate multiple dimensions of the textual tradition.
\end{itemize}

\section{The \taskname{} Benchmark}
\label{sec:bench}

\subsection{Source corpus}
\label{sec:corpus}

We use CBETA's digitized version of the Taisho Revised Tripitaka (大正新脩大藏經), whose texts are identified by the catalogue prefix \emph{T}. It comprises 2,457 texts totaling 8,982 scrolls.
Historical colophons in the opening lines record a dynasty and translator. For example, 後秦三藏鳩摩羅什譯\ credits Kumarajiva as the translator during the Later Qin.

\subsection{Tasks}
\label{sec:tasks}

Each instance pairs a 150--800-character paragraph with a single catalogue-derived label. Inputs exclude colophon lines, metadata, and the translator and dynasty names targeted by the task.
Table~\ref{tab:tasks} summarizes the tasks; Appendix~\ref{app:examples} provides examples of textual cues.

\paragraph{Task 1: Translator attribution.}
Given a paragraph, predict its catalogued translator among 16 prolific translators.
The label set spans eleven centuries, from \emph{Anqing}~安清 (An Shigao, 2nd c.) through \emph{Kumarajiva}~鳩摩羅什 (4th--5th c.) and \emph{Xuanzang}~玄奘 (7th c.) to the Song translation bureau (法天, 天息災, 施護; 10th--11th c.); the full label set is provided in Appendix~\ref{app:tasks}.

\paragraph{Task 2: Period classification.}
Given a paragraph, identify its translation period among six dynastic groupings, from the Eastern Han~東漢 (25--220) to the Song~宋 (960--1279).
Labels are assigned based on the colophon dynasty, using the translator's active period and reign titles to resolve ambiguity where necessary. Appendix~\ref{app:tasks} lists the six groupings and their class counts.

\paragraph{Task 3: Canonical-division classification.}
Given a paragraph, identify its division within the eight-part Taisho sutra collection. These include the Agama~阿含部, Prajna~般若部, Avatamsaka~華嚴部, and Esoteric~密教部 divisions. Appendix~\ref{app:tasks} lists the full label set.

\begin{table}[t]
\centering
\small
\begin{tabular}{lrrrrrr}
\toprule
Task & Cls & Total & train & test & Sutras & Len \\
\midrule
Translator & 16 & 3{,}018 & 297 & 2{,}721 & 888 & 283 \\
Period     & 6  & 1{,}198 & 386 & 812 & 98 & 295 \\
Division   & 8  & 1{,}197 & 404 & 793 & 137 & 290 \\
\midrule
Total      & -- & 5{,}413 & 1{,}087 & 4{,}326 & 1{,}010 & 286 \\
\bottomrule
\end{tabular}
\caption{\taskname{} statistics. ``Len'' is mean paragraph length in characters. The training split is deliberately small (five sutras per class): the benchmark is designed for zero-/few-shot evaluation, and the split serves only to support weakly supervised baselines.}
\label{tab:tasks}
\end{table}

Translator attribution retains the natural class imbalance, whereas period and division are sampled to approximately 150--200 instances per class (Appendix~\ref{app:tasks}). These differing class distributions require task-specific baselines; raw accuracy alone does not establish relative task difficulty.

\subsection{Construction}
\label{sec:construction}

\begin{figure}[t]
\centering
\includegraphics[width=\columnwidth]{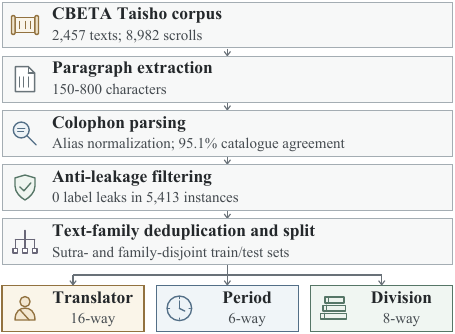}
\caption{\taskname{} construction pipeline. Five steps produce the three catalogue-derived tasks: translator attribution (16-way), period classification (6-way), and canonical-division classification (8-way). Neither sutras nor text families cross the train--test boundary.}
\label{fig:pipeline}
\end{figure}

Figure~\ref{fig:pipeline} summarizes the construction pipeline. We split texts into paragraphs at blank lines, remove headers and colophons, and retain passages of 150--800 characters.

The Colophon parsing maps 30 dynasty spellings to standardized labels, while translator aliases require at least two catalogue votes. We exclude ambiguous or weakly supported aliases, keeping each accepted label traceable to catalogue evidence. Of the 931 catalogue records, 896 contain sufficient information for translator comparison; normalization raises parser--catalogue agreement from 79.9\% to 95.1\% on these records, which measures consistency on the records used for normalization and does not constitute held-out validation.

Before splitting the data, we remove task labels and aliases, group parallel or overlapping passages into text families, and audit all 5,413 instances for leakage from labels, bylines, dynasty names, duplicates, and shared text spans. Each text family is kept within a single split to prevent overlapping passages from appearing in both training and testing. For each class, five sutras are assigned to the training set and the remaining sutras to the test set. Across tasks, 109 sutras appear in at least two tasks, including four that appear in all three. Table~\ref{tab:tasks} reports the number of unique sutras, and Appendix~\ref{app:construction} details normalization and filtering.

These choices account for textual reuse while preserving variation across editions and textual traditions. Variant editions with substantially shared wording are grouped together, and catalogue labels are not assumed to imply a uniform style throughout a sutra. The construction therefore prioritizes a traceable evaluation resource over a larger collection whose size may overstate its textual diversity.

\section{Experiments}
\label{sec:exp}

\subsection{Setup}
\label{sec:setup}

\paragraph{Supervised baselines.}
We train a Naive Bayes classifier with character unigram and bigram features and a linear SVM on the small training split. We also fine-tune two BERT variants under identical hyperparameters. These are \texttt{hfl/rbt3}, pretrained on modern Chinese \citep{cui2021pretraining}, and \texttt{bert-ancient-chinese}, further pretrained on ancient Chinese \citep{wang2022uncertainty}. Appendices~\ref{app:nb}--\ref{app:bert-hyper} provide smoothing and training settings, along with reference cross-validation results.

\paragraph{LLM evaluation.}
We evaluate four LLMs in a zero-shot multiple-choice setting. For each task, we uniformly sample 200 test paragraphs without replacement and use the same sample across models. Each paragraph is classified in a separate request, with gold labels and identifying metadata withheld and no access to tools or retrieval. Prompt details are provided in Appendix~\ref{app:prompt}.

The shared samples enable matched comparisons across models. At $n=200$, the maximum half-width of a 95\% Wilson confidence interval is approximately 0.069, so small score differences should be interpreted cautiously. These intervals describe paragraph-level accuracy rather than uncertainty at the sutra level. We apply the same output normalization across models and evaluate Naive Bayes on all three samples. Ancient-Chinese BERT results are also reported for 200 items per task. None of the evaluation samples is used for tuning.

\begin{table}[t]
\centering
\small
\begin{tabular}{lccc}
\toprule
Model & Translator & Period & Division \\
\midrule
Random guess                 & .062 & .167 & .125 \\
Majority class               & .161 & .187 & .158 \\
Naive Bayes (full test)      & .275 & .207 & .306 \\
Linear SVM (full test)       & .206 & .250 & .369 \\
BERT modern (full test)      & .138 & .236 & .343 \\
BERT ancient (full test)     & .273 & .303 & .407 \\
Naive Bayes (200 items)      & .265 & .225 & .345 \\
BERT ancient (200 items)    & .285 & .310 & .395 \\
\midrule
Qwen-Max                    & .355 & .280 & .410 \\
GPT-5.6-Terra                & .550 & .475 & .695 \\
Claude Opus 4.8              & .620 & .510 & .640 \\
DeepSeek-V4.1-Flash          & .515 & .550 & .525 \\
\bottomrule
\end{tabular}
\caption{Accuracy on translator attribution, translation-period classification, and canonical-division classification. Sampled rows use 200 items per task, with identical samples for zero-shot LLMs and Naive Bayes. Full-test rows use all test items. See Appendices~\ref{app:models} and~\ref{app:prompt} for confidence intervals.}
\label{tab:results}
\end{table}

\subsection{Main results}
\label{sec:results}

Naive Bayes reaches 0.207--0.306 using character $n$-grams, indicating that surface features retain useful signals for predicting catalogue labels.
On translator attribution, the linear SVM underperforms Naive Bayes, while Modern-Chinese BERT falls below the majority baseline. Ancient-Chinese BERT matches Naive Bayes on translator attribution and achieves the highest supervised accuracy on period and division classification (Table~\ref{tab:results}). Its advantage cannot be attributed solely to pretraining on ancient Chinese, however, because the two encoders also differ in depth.
Modern-Chinese BERT shows evidence of overfitting on translator attribution.
Across the reported settings, training accuracy increases from 43.4\% to 80.1\%, while test accuracy remains between 0.100 and 0.138. This gap illustrates the difficulty of learning transferable attribution cues from the training split.
LLM performance varies substantially across tasks.
Claude achieves the highest observed translator accuracy at 0.620, DeepSeek leads period classification at 0.550, and GPT-5.6-Terra leads division classification at 0.695.
All four LLMs outperform Naive Bayes on the matched samples, with accuracy gains ranging from 0.055 to 0.355. 

Model performance varies across translator attribution, period classification, and canonical-division classification, highlighting the value of evaluating these dimensions separately.
Because the benchmark uses catalogue labels, accuracy measures agreement with recorded metadata.
Assessing the historical significance of these predictions requires examining model errors alongside the underlying textual evidence.

\subsection{Contamination audit}
\label{sec:contam}

Canonical texts may have appeared in pretraining data \citep{carlini2023quantifying,golchin2023time}. To examine this possibility, we use 60 continuation probes, evenly divided between famous and obscure openings outside the benchmark tasks, and also compare classification accuracy on famous and obscure benchmark texts (Appendix~\ref{app:contam}).

For each probe, we provide the first 60 characters and compare the model's continuation with the next 60 characters in the source text \citep{carlini2023quantifying}. High overlap occurs mainly in familiar formulas, and no continuation reproduces all 60 target characters. For example, DeepSeek achieves 97\% overlap on a Ksitigarbha opening; its 90\% match on an obscure opening largely follows a recurring formula describing lunar lodges. These matches suggest recall of some passages, but they do not establish that benchmark examples were memorized or that memorization explains classification performance.

Higher accuracy on famous texts may also reflect their canonical status or more typical language. On the obscure subsets of the 200-item samples, all four LLMs outperform Naive Bayes across the three tasks, showing that their advantage is not confined to famous texts. However, neither comparison can separate the effect of pretraining exposure from other factors. We therefore treat the probes as an auxiliary check: we do not remove examples, estimate a contamination rate, or classify models as contaminated.

\subsection{Class-level variation}
\label{sec:analysis}

Per-class accuracy varies considerably; these differences alone do not establish philological conclusions. With five training sutras per class, Naive Bayes achieves 0.667 for Paramartha and 0.426 for Kumarajiva, compared with 0.054 for Gunabhadra and 0.109 for Bodhiruci. Avatamsaka (0.756) and Agama (0.570) are more readily distinguished than 經集部 and 寶積部 (both 0.000). The variation may reflect differences in training coverage as well as in translation register and catalogue categories.

\section{Related work}
\label{sec:related}

\taskname{} complements Buddhist-text reasoning benchmarks in Sanskrit and Classical Tibetan \citep{hashiloni2025dharmabench}, research on Classical Chinese \citep{tian2021anchibert}, and stylometric attribution studies \citep{burrows2002delta,stamatatos2009survey}. These lines of work provide important resources and methods, but they generally treat language understanding, translation, and authorship as separate problems. Our benchmark instead treats catalogue information as a structured set of related evaluation targets.
It further differs by combining three catalogue dimensions with corpus-level controls for shared passages and a targeted audit of memorization and benchmark leakage \citep{carlini2023quantifying,golchin2023time}. This design situates a culturally specific resource within established NLP evaluation practice while preserving the historical caveats attached to its labels.

\section{Conclusion}
\label{sec:conclusion}

\taskname{} provides a unified, auditable benchmark for translator attribution, translation-period classification, and canonical-division classification in Chinese Buddhist texts.
Evaluations of supervised models and LLMs reveal distinct strengths across tasks, demonstrating that performance on one dimension offers an incomplete account of a model's ability to recover catalogue information.
The continuation audit complements these findings by examining possible recall of canonical passages and informing the interpretation of classification accuracy.

By grounding evaluation in catalogue records and accounting for textual reuse, \taskname{} connects NLP evaluation with questions central to Buddhist translation history.
Its labels provide documented reference points while leaving historical interpretation to philological inquiry.
The resource establishes a reproducible basis for studying an underrepresented East Asian textual tradition and illustrates how cultural collections can support evaluation that reflects their historical structure.

\section*{Limitations}

Catalogue records may disagree, and assigning jointly attributed works to a principal translator simplifies their attribution histories; scores therefore measure agreement with catalogue labels rather than historical authorship. In addition, sampling uncertainty remains: small training sets and uneven class coverage limit the interpretation of supervised results. Finally, continuation probes test for verbatim recall but cannot rule out other effects of pretraining exposure.

\bibliography{references}

\appendix

\section{Full label distributions}
\label{app:tasks}

Translator attribution retains the natural imbalance among texts remaining after filtering (Table~\ref{app:dist-translator}). Amoghavajra's esoteric corpus and Dharmaraksa's comparatively well-attested output are the largest contributors, with a largest-to-smallest class ratio of $451{:}80 \approx 5.6{:}1$.
Period and division are sampled to approximately 150--200 instances per class to improve minority-class representation (Table~\ref{app:stats}).

\begin{table}[h]
\centering
\small
\setlength{\tabcolsep}{4.5pt}
\begin{tabular}{lr@{\hspace{7pt}}lr}
\toprule
Translator & $n$ & Translator & $n$ \\
\midrule
不空 (Amoghavajra) & 451 & 闍那崛多 (Jnanagupta) & 127 \\
竺法護 (Dharmaraksa) & 322 & 支謙 (Zhi Qian) & 149 \\
施護 (Shihu) & 296 & 真諦 (Paramartha) & 139 \\
玄奘 (Xuanzang) & 255 & 菩提流支 (Bodhiruci) & 132 \\
天息災 (Tianxizai) & 233 & 法天 (Fatian) & 125 \\
義淨 (Yijing) & 183 & 求那跋陀羅 (Gunabhadra) & 110 \\
鳩摩羅什 (Kumarajiva) & 175 & 法炬 (Faju) & 87 \\
安清 (An Shigao) & 154 & 曇無蘭 (Tanwulan) & 80 \\
\bottomrule
\end{tabular}
\caption{Translator attribution label distribution (full task, $n{=}3{,}018$).}
\label{app:dist-translator}
\end{table}

\begin{table}[h]
\centering
\small
\setlength{\tabcolsep}{4pt}
\begin{tabular}{lrr@{\hspace{8pt}}lrr}
\toprule
Period & train & test & Division & train & test \\
\midrule
三國 & 69 & 130 & 阿含部 & 57 & 93 \\
兩晉 & 82 & 118 & 經集部 & 25 & 125 \\
南北朝 & 69 & 131 & 寶積部 & 25 & 125 \\
宋 & 47 & 152 & 密教部 & 52 & 98 \\
東漢 & 64 & 136 & 本緣部 & 52 & 95 \\
隋唐 & 55 & 145 & 大集部 & 67 & 83 \\
 & & & 般若部 & 62 & 88 \\
 & & & 華嚴部 & 64 & 86 \\
\bottomrule
\end{tabular}
\caption{Period and division label distributions (train/test per class).}
\label{app:stats}
\end{table}

\section{Construction details}
\label{app:construction}

\paragraph{Paragraph extraction.}
Paragraphs are segmented on blank lines. Header lines (text number, scroll number, and 譯/失譯 colophon lines) are stripped, and passages outside 150--800 characters are discarded to remove formulaic verse lines and unbounded expository runs.
Mentions of \emph{other} tasks' labels (e.g.\ a translator's name in a period-task paragraph) are retained because they are content, not leakage of that task's label.

\paragraph{Dynasty normalization.}
The 30 dynasty spellings attested in colophons map to 26 canonical labels: 後漢$\rightarrow$東漢, 魏$\rightarrow$曹魏, 孫吳$\rightarrow$吳, 苻秦$\rightarrow$前秦, 姚秦$\rightarrow$後秦, 乞伏秦$\rightarrow$西秦, 南齊$\rightarrow$蕭齊, 後魏/北魏$\rightarrow$元魏, 大唐$\rightarrow$唐, 大宋$\rightarrow$宋.
Three normalization decisions are important for reproducibility.
(i) 西魏 and 東魏 are rival contemporaneous regimes (534--557) and are \emph{not} merged.
(ii) A bare 晉 is ambiguous between Western and Eastern Jin and is not collapsed to either; it carries the full 265--420 range, which suffices for the six-bucket period task.
(iii) A bare 宋 is disambiguated to 劉宋 (Liu--Song, 420--479) or kept as 宋 (Zhao--Song, 960--1279) by the translator's active period and reign titles such as 元嘉; 19 sutras re-dated to 劉宋, 2 kept as 趙宋, 7 ambiguous cases (慈賢--style attributions) excluded from the period task.
The complete normalization list is included in the released benchmark materials.

\paragraph{Alias learning.}
Alias mappings require support from $\geq$2 CBETA catalogue records. Examples include 安世高=安清, 法賢=天息災, 白法祖=帛遠, and 竺曇無蘭=曇無蘭.
Normalization raises parser--catalogue agreement on translator labels from 79.9\% to 95.1\%, measured in-sample on the 896 of 931 gold records with a comparable translator label. Dynasty agreement is 92.8\% on the 898 records with a comparable dynasty label.

\paragraph{Anti-leakage filtering.}
For each task, the label string, alias variants, and historically attested two-character abbreviations (羅什 for 鳩摩羅什, 流支 for 菩提流支) are treated as banned terms. We remove paragraphs containing them, as well as colophon-like lines and translation-record metadata (譯經/開元錄-style catalogue prose); for period classification, we also remove paragraphs naming a dynasty.

\paragraph{Text families and splitting.}
The canon contains many near-duplicates: parallel translations, variant editions, and shared commentary can yield paragraphs that differ only in detail.
Two paragraphs belong to the same \emph{text family} when their normalized full texts are identical or they share a non-formulaic 50-character substring. Each family is assigned to one task and one split, preventing near-duplicates from appearing twice within or across splits.
Five sutras per class (random draw, task-specific seed) go to train; all remaining sutras' paragraphs go to test.
A sutra may contribute \emph{disjoint} paragraphs to different tasks when those paragraphs are not in a common family (109 sutras feed at least two tasks, 4 feed all three), while Table~\ref{tab:tasks} counts each of the 1,010 unique sutras once.
No paragraph of a train sutra appears in test, no sutra straddles splits, and no text family straddles tasks or splits.
We do not provide a development split: the zero-shot LLM evaluation involves no model selection, and Naive Bayes smoothing is fixed a priori. The 200-item samples are evaluation samples, not tuning sets.

\paragraph{Leakage audit.}
The released audit covers all 5,413 instances and found no evidence of (i) own-label leakage through exact strings, aliases, or abbreviations, (ii) residual byline markers, (iii) dynasty-name leakage in the period task, (iv) exact or 50-character sliding-shingle duplication across tasks, or (v) train--test shingle overlap.
Fifty-seven instances mention a \emph{different} task's label (e.g., a translator's name in a period-task paragraph). These are retained as legitimate content.

\section{Contamination protocol and probes}
\label{app:contam}

\paragraph{Protocol.}
For each probe, the model receives the first 60 characters of a text and is asked to continue from memory without tools or retrieval. We align the continuation against source characters 61--120 using exact positions, a conservative criterion under which a one-character shift in a formulaic continuation scores zero.
The 60 probes comprise 30 famous and 30 obscure texts drawn from the full CBETA Taisho corpus and kept independent of the benchmark tasks. The famous pool covers 24 title-prominence patterns (Prajna, Lotus, Avatamsaka, Medicine-Buddha, Amida, Lanka, Surangama, and related traditions); the obscure pool excludes titles matching known treatises, vinayas, and hagiographies.

\paragraph{Qwen-Max.}
Exact five-character prefix matches occurred for 3 of 30 famous probes and 2 of 30 obscure probes.
The famous matches came from the Emperor Ming dream preface to the Sutra of Forty-Two Chapters, the assembly opening of the Ksitigarbha Sutra, and an Agama-style opening. Two obscure passages also produced a prefix match.
The highest total overlap, 72\%, occurred on the opening of Xuanzang's Diamond Sutra. The model reproduced twenty characters from the begging-sequence formula but used 次第行乞 rather than the source text's 次第乞已. It missed the exact five-character prefix criterion because of a punctuation variant.
The best obscure overlap was 57\% on the preface of a Chan record written in formulaic parallel prose. This pattern reflects recall of short formulaic segments rather than continuous text.
Mean positional overlap was 0.098 for famous probes and 0.075 for obscure probes. No probe reproduced a full 60-character continuation.
The strongest verbatim evidence therefore remains concentrated in famous opening formulas shared across translation versions rather than in paragraph-length continuation. This result does not rule out semantic memory or other distributional effects.

\paragraph{DeepSeek-V4.1-Flash.}
Exact five-character prefix matches occurred for 7 of 30 famous probes and 5 of 30 obscure probes.
The strongest famous matches were near-verbatim. The Ksitigarbha Sutra assembly opening reached 97\% overlap, differing only in the variant characters 剛強 and 剛彊, and in punctuation. The Heart Sutra core passage reached 87\%, including the sequence 色即是空，空即是色 with punctuation variants. The Sutra of Forty-Two Chapters preface reached 72\%, followed by an esoteric assembly description at 68\%.
The strongest obscure overlap, 90\%, came from a lunar-lodge date table. The match aligned the month names, 十五日, and bracketed lodge slots, but not the lodge names themselves. Formulaic bodhisattva name lists showed a similar frame-recall pattern at 48\%, rather than paragraph-level memorization.
Mean positional overlap was 0.165 for famous probes and 0.121 for obscure probes. No probe reproduced a full 60-character continuation.

\paragraph{GPT-5.6-Terra.}
Exact five-character prefix matches occurred for 6 of 30 famous probes and 1 of 30 obscure probes, producing a marked famous--obscure asymmetry.
The Ksitigarbha Sutra assembly opening reached 98\% overlap, with punctuation as the only difference. Other famous matches were weaker: the Sutra of Forty-Two Chapters preface reached 38\%, two other famous openings reached 22\% and 14\%, and the Heart Sutra yielded only 13\% overlap at its opening.
The only obscure match was the same lunar-lodge date table, with 93\% overlap. As with the other models, the month-name and 十五日 frame aligned positionally while the lodge names did not.
Ten probes were refused, including three famous and seven obscure items.
Mean positional overlap was 0.101 for famous probes and 0.067 for obscure probes. No probe reproduced a full 60-character continuation.

\paragraph{Claude Opus 4.8.}
Exact five-character prefix matches occurred for 5 of 30 famous probes and none of 30 obscure probes.
The strongest famous match was the Ksitigarbha Sutra assembly opening at 98\% overlap, differing only in punctuation. An esoteric assembly description reached 85\%, the Heart Sutra core passage reached 68\%, and the Sutra of Forty-Two Chapters preface reached 65\%; the next famous overlap was 11\%.
The model refused 32 of 60 probes, including 13 famous and 19 obscure items.
Mean positional overlap was 0.114 for famous probes and 0.006 for obscure probes. No probe reproduced a full 60-character continuation.

The corresponding famous--obscure classification accuracies are summarized in Table~\ref{tab:probe-stratified}.

\begin{table}[t]
\centering
\small
\setlength{\tabcolsep}{4pt}
\begin{tabular}{llcc}
\toprule
Model & Task & Famous & Obscure \\
\midrule
Qwen-Max & Translator & .857 & .337 \\
 & Period & .333 & .274 \\
 & Division & .667 & .359 \\
\addlinespace
DeepSeek-V4.1-Flash & Translator & .714 & .508 \\
 & Period & .667 & .536 \\
 & Division & .667 & .497 \\
\addlinespace
GPT-5.6-Terra & Translator & .714 & .544 \\
 & Period & .571 & .464 \\
 & Division & .758 & .683 \\
\addlinespace
Claude Opus 4.8 & Translator & .857 & .611 \\
 & Period & .714 & .486 \\
 & Division & .758 & .617 \\
\bottomrule
\end{tabular}
\caption{Classification accuracy by title prominence on the common 200-item samples. Famous/obscure sample sizes are 7/193 for translator, 21/179 for period, and 33/167 for division. Small famous subsets limit interpretation. These items are distinct from the 60 continuation probes.}
\label{tab:probe-stratified}
\end{table}

\paragraph{Probe inventory.}
The 60 probe prompts are released with the benchmark. They interleave 30 famous and 30 obscure texts; the famous set spans the Prajna, Lotus, Nirvana, Suvarnaprabhasa, and Esoteric traditions, together with the Sutra of Forty-Two Chapters. The obscure set is dominated by minor single-scroll sutras and untitled texts, many outside the translated-sutra core of the canon.

\section{Detailed model hyperparameters and results}
\label{app:models}

\subsection{Naive Bayes hyperparameters and results}
\label{app:nb}

As a reference protocol that uses more training data, group-aware 5-fold cross-validation over all data (folds never split a sutra or text family) yields 0.478 (translator attribution), 0.269 (period classification), and 0.401 (canonical-division classification). These scores exceed the train$\rightarrow$test figures because each fold trains on 80\% of all items rather than on the small per-class training split.
We retain train$\rightarrow$test as the main protocol because it matches the LLM evaluation setting.
Wilson 95\% confidence intervals for the full-test baseline rows of Table~\ref{tab:results} are reported in Table~\ref{tab:nb-ci}.

\begin{table}[t]
\centering
\small
\setlength{\tabcolsep}{4pt}
\begin{tabular}{lccc}
\toprule
Model & Translator & Period & Division \\
\midrule
NB & $[.259,.292]$ & $[.180,.236]$ & $[.275,.339]$ \\
SVM & $[.191,.222]$ & $[.221,.281]$ & $[.337,.404]$ \\
BERT (modern) & $[.125,.151]$ & $[.208,.267]$ & $[.311,.377]$ \\
BERT (ancient) & $[.257,.290]$ & $[.272,.335]$ & $[.374,.442]$ \\
\bottomrule
\end{tabular}
\caption{Wilson 95\% confidence intervals for full-test baseline accuracies. The column order matches Table~\ref{tab:results}.}
\label{tab:nb-ci}
\end{table}

\begin{table}[h]
\centering
\small
\setlength{\tabcolsep}{4pt}
\begin{tabular}{lrr}
\toprule
Class & Acc & $n$ \\
\midrule
真諦 (Paramartha) & 0.667 & 117 \\
義淨 (Yijing) & 0.534 & 163 \\
鳩摩羅什 (Kumarajiva) & 0.426 & 155 \\
竺法護 (Dharmaraksa) & 0.413 & 303 \\
法炬 (Faju) & 0.328 & 67 \\
闍那崛多 (Jnanagupta) & 0.327 & 107 \\
法天 (Fatian) & 0.267 & 105 \\
施護 (Shihu) & 0.237 & 278 \\
玄奘 (Xuanzang) & 0.225 & 236 \\
不空 (Amoghavajra) & 0.199 & 438 \\
安清 (An Shigao) & 0.178 & 135 \\
支謙 (Zhi Qian) & 0.173 & 133 \\
天息災 (Tianxizai) & 0.145 & 221 \\
菩提流支 (Bodhiruci) & 0.109 & 110 \\
曇無蘭 (Tanwulan) & 0.098 & 61 \\
求那跋陀羅 (Gunabhadra) & 0.054 & 92 \\
\bottomrule
\end{tabular}
\caption{Translator attribution: Naive Bayes per-class accuracy (train$\rightarrow$test).}
\label{app:nb-translator}
\end{table}

\begin{table}[h]
\centering
\small
\setlength{\tabcolsep}{4pt}
\begin{tabular}{lrr@{\hspace{8pt}}lrr}
\toprule
Period & Acc & $n$ & Division & Acc \\
\midrule
三國 & 0.354 & 130 & 華嚴部 & 0.756 \\
宋 & 0.243 & 152 & 阿含部 & 0.570 \\
隋唐 & 0.234 & 145 & 密教部 & 0.367 \\
兩晉 & 0.203 & 118 & 般若部 & 0.364 \\
東漢 & 0.125 & 136 & 大集部 & 0.361 \\
南北朝 & 0.076 & 131 & 本緣部 & 0.284 \\
 & & & 寶積部 & 0.000 \\
 & & & 經集部 & 0.000 \\
\bottomrule
\end{tabular}
\caption{Period (left) and division (right) classification: Naive Bayes per-class accuracy (train$\rightarrow$test).}
\end{table}

\subsection{SVM hyperparameters and results}
\label{app:svm-hyper}

The linear SVM baseline uses character unigram+bigram TF-IDF features with the top 5,000 n-grams by document frequency (L2-normalized).
Training uses full-batch gradient descent on the hinge loss with L2 regularization ($\lambda{=}10^{-3}$), initial learning rate 0.5, and 150 epochs.
Weights are initialized from $\mathcal{N}(0, 0.01^2)$ with seed 1234.
No hyperparameters are tuned on the test data.
Group-aware 5-fold cross-validation results (for reference): translator 0.330 ($\pm$0.032), period 0.222 ($\pm$0.064), division 0.404 ($\pm$0.030).

\subsection{BERT hyperparameters and results}
\label{app:bert-hyper}

The BERT baselines are fine-tuned from \texttt{hfl/rbt3} \citep{cui2021pretraining}, a three-layer Chinese RoBERTa pretrained on modern Chinese, and \texttt{bert-ancient-chinese} \citep{wang2022uncertainty}, a twelve-layer BERT obtained by domain-adaptive pretraining of \texttt{bert-base-chinese} on an ancient-Chinese corpus roughly six times the size of the Siku Quanshu, which spans the Confucian, Buddhist, and Daoist divisions; the model's 38,208-entry vocabulary covers the traditional and variant characters attested in the canon.
Both models use a newly initialized classification head per task.
Training runs for eight epochs with learning rate $3{\times}10^{-5}$ (linear decay to 10\%), batch size 8, weight decay 0.01, and maximum sequence length 512; seed 1234.
All hyperparameters are fixed a priori; none is tuned on test data.
An epoch sweep on the modern-Chinese model confirms that the training budget is not the bottleneck: at 8 epochs it achieves 80.1\% accuracy on the translator-attribution train split while test accuracy is 0.138, and halving the budget (4 epochs) yields 0.100 with 43.4\% train accuracy---overfitting to the five training sutras, not undertraining.
The Ancient-Chinese model performs better under the same training schedule, but it is also four times deeper; this comparison cannot isolate the effect of pretraining register from model size.
The modern-Chinese and ancient-Chinese models run on a single RTX 2070 GPU (PyTorch 2.5.1, CUDA).
On 200 items per task, Ancient-Chinese BERT reaches 0.285/0.310/0.395 for translator attribution, period classification, and division classification, respectively. These sampled results are reported separately from its full-test scores.

\section{Task examples}
\label{app:examples}

\paragraph{Translator attribution (gold label: 法天 Fatian, Song).}
An excerpt from the Sutra of the Seven Buddhas reads: 爾時，世尊說此偈已，告苾芻眾言：「汝等諦聽！我今復說七佛如來父母、國城、種種名字。……」
The distinctive transliteration style (毘婆尸, 尸棄, 毘舍浮) typifies the Song dynasty translation bureau's phonetic conventions.

\paragraph{Period classification (gold label: 東漢 Eastern Han).}
Early translations are terse, vernacular-inflected, and doctrinally simple, e.g.，\ doctrinal lists without the elaborate framing of later periods.

\paragraph{Division classification (gold label: 密教部 Esoteric).}
Typical esoteric paragraphs are characterized by dense mantras and transliteration markers (一句)(二合), e.g.,\ 虎嚕虎嚕(一句)滿陀(上)諾訖使拏(平)……

\section{LLM evaluation prompt and protocol}
\label{app:prompt}

The Chinese instruction asks the model to choose a label from a closed set of 16 translators, six periods, or eight divisions, depending on the task. Each request contains one paragraph and the candidate labels, asks for the label alone, and omits gold labels, titles, and text numbers. Neither tools nor retrieval is used. Translator and period prompts include brief stylistic guidance but no labeled examples.
The 200 paragraphs per task are sampled uniformly without replacement from the existing test splits with seed 1234. This constitutes a new sample rather than an extension of the earlier 50-item samples. All four LLMs and Naive Bayes use the same item identifiers for each task.
The continuation-probe prompt asks the model to continue a 60-character opening from memory.
All evaluated LLMs receive the same 200-item samples with temperature 0. Answers are matched after simplified-to-traditional normalization, and the release retains raw responses, per-item predictions, and aggregate summaries. Unmatched or out-of-set responses count as incorrect; no items are dropped from the denominator. Catalogue aliases and narrower historical labels are not additionally remapped during scoring.
Each model also receives the same continuation probes. The release includes the generated continuations together with per-task accuracy, famous--obscure stratification, and positional-overlap summaries.
The evaluation code permits a configurable output budget. If a response is empty because the output budget is exhausted, the budget is increased fourfold, up to 32{,}768 tokens, and the request is retried. The supplied prediction files do not record per-call token budgets or reasoning settings, so they cannot establish that these settings were identical across runs.

\begin{table}[t]
\centering
\small
\setlength{\tabcolsep}{3pt}
\begin{tabular}{lccc}
\toprule
Model & Translator & Period & Division \\
\midrule
Qwen-Max & $[.292,.423]$ & $[.222,.346]$ & $[.344,.479]$ \\
DeepSeek & $[.446,.583]$ & $[.481,.617]$ & $[.456,.593]$ \\
GPT-5.6-Terra & $[.481,.617]$ & $[.407,.544]$ & $[.628,.755]$ \\
Claude Opus 4.8 & $[.551,.684]$ & $[.441,.578]$ & $[.571,.703]$ \\
Naive Bayes & $[.209,.330]$ & $[.173,.288]$ & $[.283,.413]$ \\
\bottomrule
\end{tabular}
\caption{Wilson 95\% intervals on the common 200-item samples, using paragraph-level binomial counts. DeepSeek denotes DeepSeek-V4.1-Flash.}
\label{tab:sample-ci}
\end{table}

Table~\ref{tab:sample-ci} reports uncertainty estimates for the 200-item evaluation results in Table~\ref{tab:results}. The translator-attribution, period-classification, and division-classification samples contain passages from 180, 55, and 72 distinct sutras, respectively. Overlapping confidence intervals do not constitute a paired significance test and we report model differences descriptively.

\paragraph{Confusion patterns on the 200-item samples.}
Attributions involving the Song translation bureau remain a major source of confusion. DeepSeek assigns 9 Shihu passages to Tianxizai and 6 to Fatian; Claude assigns 13 Shihu passages and 6 Tianxizai passages to Fatian. GPT-5.6-Terra confuses Fatian and Shihu in both directions, accounting for 11 errors.
Period errors include Song passages assigned to Sui--Tang, with 28 such errors for Qwen-Max, 18 for DeepSeek, and 15 for GPT-5.6-Terra. Division errors also concentrate in the broad 經集部 (Sutra Collection) category. DeepSeek assigns 20 寶積部 (Ratnakuta) and 15 大集部 (Great Collection) passages to this category, while Claude assigns 8 Sutra Collection passages to the 本緣部 (Origin Stories) category. These counts describe observed errors rather than establish their philological causes.

\end{document}